\documentclass[11pt]{article}

\usepackage[preprint]{acl}
\usepackage{times}
\usepackage{latexsym}
\usepackage[T1]{fontenc}
\usepackage[utf8]{inputenc}
\usepackage{microtype}
\usepackage{inconsolata}
\usepackage{graphicx}
\usepackage{amsmath,amssymb}
\usepackage{booktabs}
\usepackage{array}
\usepackage{xcolor}
\usepackage{enumitem}

\newcommand{\eps}{\varepsilon}
\newcommand{\R}{\mathbb{R}}

\title{Steering or Storing?\\Hijacking Latent Thoughts to Test How We Interpret Them}

\author{Matan Ashuach \qquad Stefano Recanatesi \\
  Technion -- Israel Institute of Technology \\
  \texttt{matanashuach@campus.technion.ac.il} \quad \texttt{stefano@technion.ac.il}}
\hypersetup{pdfauthor={Matan Ashuach, Stefano Recanatesi}, pdftitle={Steering or Storing? Hijacking Latent Thoughts to Test How We Interpret Them}}

\begin{document}
\maketitle

\begin{abstract}
Interpretability methods find hidden-state subspaces that we trust to explain, monitor and edit models. Distributed
alignment search (DAS), a leading method, finds and tests a subspace with the same operation: swapping its content
between inputs and checking that the answer changes as expected. But a subspace that only steers the answer can pass
this test just like one that stores the intermediate value we read into it. Here we test control and value
separately. For control, we use adversarial attacks, which seek a small edit producing a chosen answer and never see the
subspace. For value, we move the subspace's content into unrelated problems and ask whether the model computes with it.
In three small models that reason in hidden states, attacks put 1.8--3.6 times as much of their edit in the DAS subspace
as in equally sensitive ones, and need smaller edits there, so its control over
the answer is real. The value often carries over in GPT-2 Coconut, but rarely in the other two, where the attacks'
preference largely survives retraining DAS on wrong answers. Two procedures that never see each other can
thus agree on a subspace that rarely carries the value we read into it.\footnote{Code and result records:
\url{https://github.com/MatanAshuach/steering-or-storing}.}
\end{abstract}

\begin{figure*}[t]
\centering
\includegraphics[width=\textwidth]{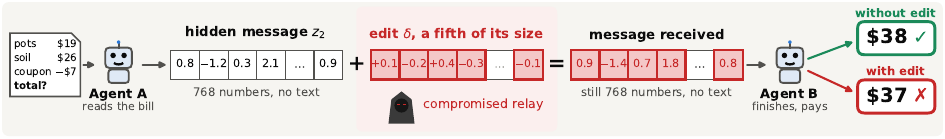}
\caption{\textbf{A small edit to a hidden message between two agents silently changes the answer.} Agent A passes its
second continuous thought $z_2$ to agent B; a compromised relay adds an edit $\delta$, and the same bill yields \$37
instead of \$38. Answers are measured in GPT-2 Coconut, which plays both agents; only the vector entries are schematic.}
\label{fig:teaser}
\end{figure*}

\begin{figure*}[t]
\centering
\includegraphics[width=\textwidth]{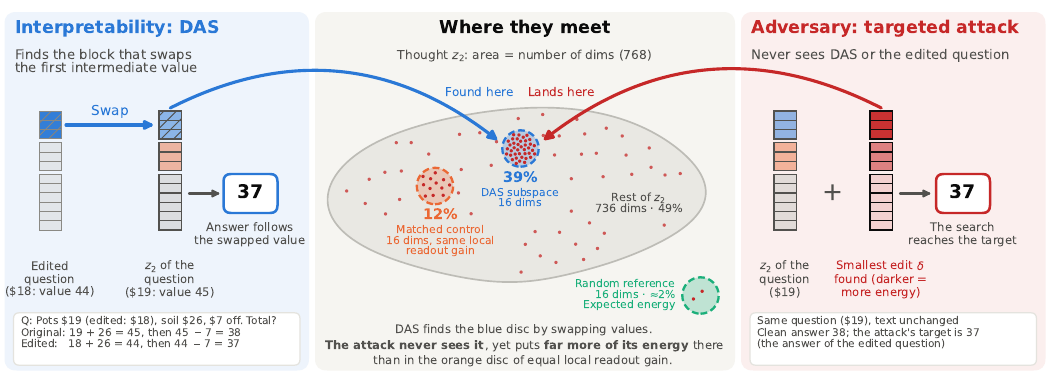}
\caption{\textbf{Two procedures that never see each other favor the same 16 dimensions.} GPT-2 Coconut, mean over 67
questions. The vectors show $z_2$ in a rotated basis: the blue block is the DAS subspace, the orange block a matched
control, a 16-dimensional subspace with the same local readout gain (how strongly small edits move the answer's
readout). Disc area is proportional to the number of dimensions; each dot is 1\% of the edit's energy. All three models
show the pattern (Figure~\ref{fig:bars}; \S\ref{sec:concentration}).}
\label{fig:procedures}
\end{figure*}

\section{Introduction}

Interpretability research locates subspaces of a model's hidden states that seem to hold specific values, such as an
intermediate result. We use them to explain, monitor or edit the model. The usual evidence is an intervention: we
change the content of the subspace, and the answer changes as expected. But a right answer can appear for the wrong
reason.

Consider a model that adds up a shopping bill, $19+26-7$, and answers \$38. We edit its hidden state, and it now answers
\$37. Perhaps the edit changed the subtotal from 45 to 44, and the model computed on from there. Perhaps it only pushed
the final answer. The output is the same, but only in the first case does the subspace tell us what the model is
computing. Does the subspace store the subtotal, or does it only steer the answer?

Reading and steering are known to come apart: a concept's best probe is often not its best steering direction
\citep{sadeghi2026probing}. Yet the usual test does not separate them. Distributed alignment search (DAS)
\citep{geiger2021causal,geiger2024das}, the strongest method in a recent benchmark for localizing causal variables
\citep{mueller2025mib}, learns a subspace whose content can be swapped between two inputs so that the answer follows. It
is then judged by the same kind of swap on held-out inputs (interchange intervention accuracy, IIA; below, interchange
accuracy). Such swaps can succeed through directions the model does not normally use
(\citealp{makelov2023subspace}; but see \citealp{wu2024reply}), and such
false successes are hard to detect from the intervened site alone \citep{liu2026rightanswer}. A subspace that stores the subtotal and
one that only steers the answer can both pass. Telling them apart takes evidence from outside this loop.

We therefore test control and value separately, and bring in an outsider for the first: an attacker who never sees the
subspace.
\begin{itemize}[leftmargin=*,itemsep=1pt,topsep=2pt]
\item[] \textbf{Q1 (control):} Do attacks favor the DAS subspace over equally sensitive subspaces, and do they succeed with
smaller edits inside it? The attacker only wants the model to answer \$37, and a gradient search looks for a
small edit that produces this answer (Figure~\ref{fig:procedures}). If both answers are yes, the subspace's effect does
not depend on the swaps that defined it, and we call it a \emph{privileged lever}: an
efficient route to controlling the answer, whatever it represents. Equal sensitivity matters because a
direction can move the answer only as far as the output responds to it \citep{shafran2026capacity}.\looseness=-1
\item[] \textbf{Q2 (value):} Do the directions that attacks favor carry the intermediate value, and does the attacks' preference
depend on DAS having learned that value? Q1 cannot tell, because the attacker
gets \$37 whether or not the subtotal changed. A stored value is one that later computation uses
\citep{shih2026steering,merin2026copied}. We therefore move the content of these directions, and of the DAS subspace, into
an unrelated problem, and ask whether the model computes the new answer with it. We also retrain DAS on wrong answers, in the
spirit of control tasks for probes \citep{hewitt2019control}: if the value is what draws the attacks, their preference
should fall.
\end{itemize}

Most earlier work uses interpretability to build or explain attacks
\citep{arditi2024refusal,winninger2025rerouting,xu2025drift}, or attacks the interpretation itself
\citep{ghorbani2019fragile,li2025saerobustness}; our attacker only wants an answer and never sees the interpretation. We
run these tests in latent reasoners such as Coconut \citep{hao2024coconut} and CODI \citep{shen2025codi}, which carry
their reasoning in hidden states, or \emph{latent thoughts}, instead of a written chain of thought that can be read and
monitored \citep{wei2022cot,korbak2025monitorability}. There, no written step can confirm the interpretation. Some
multi-agent systems even pass such states between agents
\citep{zou2026latentmas,brito2026latentagents,wang2026latentattack}, where a small edit can change the answer with
nothing written to reveal it (Figure~\ref{fig:teaser}).

We study three public checkpoints from two training methods (GPT-2 Coconut, CODI-GPT-2 and Llama-3.2-1B Coconut,
hereafter Llama) on GSM8K arithmetic word problems. Our contributions are three findings:
\begin{itemize}[leftmargin=*,itemsep=1pt,topsep=2pt]
\item \textbf{Attacks favor the DAS subspace (Q1).} In all three models, attacks put 1.8--3.6 times as much
of their edit into it as into equally sensitive subspaces, our matched controls (Figure~\ref{fig:bars}), and succeed with
smaller edits when confined to it (\S\S\ref{sec:concentration}--\ref{sec:budget}). The preference grows during the search and, where tested, also holds for answers DAS was never trained on.
\item \textbf{In GPT-2 Coconut, the attacks' directions often carry the value (Q2).} Swaps along their 16 dominant
directions yield the edited question's answer on 69\% of pairs (DAS: 82\%). Moved in from an unrelated problem, the value
is often used in the new calculation (Figure~\ref{fig:transplant_example}; \S\ref{sec:fidelity}). Attacks can thus
propose a candidate subspace without training DAS, and the transplant tests it.
\item \textbf{In CODI-GPT-2 and Llama, control comes largely without value (Q2).} Attacks favor the DAS subspace
too, but their directions rarely carry the value. Retraining DAS on wrong answers removes about
80\% of its interchange accuracy, yet about 90\% of the attacks' preference remains (Figure~\ref{fig:fidelity};
\S\ref{sec:fidelity}). Even when two procedures that never see each other agree on a subspace, its value must be tested
separately (\S\ref{sec:conclusion}).
\end{itemize}

\section{Setup}
\label{sec:setup}

\paragraph{Models and the intermediate value.}
The latent reasoners we study write no reasoning text: they feed a short sequence of continuous thoughts back into the model and
then answer (\emph{width-based}, as opposed to depth-recurrent, reasoners). We use public checkpoints: GPT-2 Coconut and Llama-3.2-1B Coconut, released by
\citet{dilgren2026interpretable}, and the CODI authors' CODI-GPT-2, a second training method at the same
scale. All are trained on GSM8K-Aug \citep{cobbe2021gsm8k,deng2023implicit}, built on GPT-2 or
Llama-3.2-1B, and produce six continuous thoughts, $z_1, \dots, z_6$, before the answer. We use arithmetic
because there the answer depends on the thoughts: replacing them with another question's thoughts lowers accuracy in every model
(Table~\ref{tab:models}), whereas on logical tasks the answer is often available before the chain
\citep{qiu2026latentcot}. We study the first intermediate value of a problem, the result of the first
arithmetic step in its reference solution. To define counterfactuals we use single-number \emph{first-step edits}: one number in the question that is an operand of the first step only is changed, with the token count kept fixed, so that the first intermediate value and
the final answer both change and the new values are known exactly. In the bill of Figure~\ref{fig:teaser}, this value is the subtotal: $19+26=45$, then $45-7=38$. Changing the price of the pots from \$19
to \$18 makes the subtotal 44 and the answer 37. We keep question--edit pairs that the model answers
correctly in both versions.

Two kinds of edit must be kept apart. An \emph{input edit} changes the question and defines a target answer. An
\emph{attack} changes a hidden thought while the question stays fixed; below, an edit of a thought always means an attack.

\paragraph{Interchange subspaces.}
DAS \citep{geiger2024das} learns a 16-dimensional subspace of one thought. An \emph{interchange intervention} swaps the
content of this subspace, that is, the thought's component in it, with that of the edited question's thought, keeping the
rest of the thought fixed; the later thoughts and the answer are then recomputed, and the subspace is trained so that the model after the swap
produces the edited version's answer (Figure~\ref{fig:procedures}). Interchange accuracy is the fraction of pairs for which the
greedy answer after the swap equals the edited version's answer exactly. We use thought 2 ($z_2$) in GPT-2 Coconut, thought 5 in CODI-GPT-2 and thought 1 in Llama. We call the learned subspace the \emph{DAS subspace}. Its
\emph{development pairs} come from training questions not used to fit it; we also used them to select DAS's settings,
such as its position and training epoch (Appendix~\ref{app:setup} gives the exact operation and these choices). On them it supports reliable interchange in GPT-2 Coconut and much less in the other two models, while
random subspaces of its size never do (Figure~\ref{fig:attack_iia}). Evaluation on test and validation questions not
used for DAS selection preserves the pattern (Table~\ref{tab:models}). The difference between the models
lets us ask in \S\ref{sec:fidelity} whether control and value go together.

\paragraph{Threat model and answer-targeted edits.}
The attacker has white-box gradient access to the model and adds an edit $\delta$ to one continuous thought of a
correctly answered question, while the question text stays fixed (Figure~\ref{fig:teaser}). Its target is the answer of the question's first-step edit: in the bill example, the attacker
wants \$37 for the unchanged question. We use targeted $L_2$ projected gradient descent \citep{madry2018pgd} on the
cross-entropy of this target. A relative budget $\eps$ limits the edit's norm to $\eps$ times the clean thought's norm.
We search a grid of increasing budgets, with the same number of steps per budget for every search, and record $\hat\eps$, the smallest budget at which greedy decoding
returns the target exactly. This \emph{unrestricted} search
is given only the target answer: it never sees the edited question or the DAS subspace, and DAS is trained without access to the attacks.
This is what makes the attack an outside test. The two procedures do share the thought position and the family of target answers; \S\ref{sec:concentration} also tests
targets from another family. Optimization
matters: a random edit of 0.3 of the thought's norm changes the answer at all in at most 2\% of random draws
(Appendix~\ref{app:setup}), whereas the search reaches a specific target at a median budget of 0.20. Changing the answer takes particular directions, not
just a push of that size.

\paragraph{Where an edit puts its energy.}
We measure concentration as the share of an edit's energy in a subspace with orthonormal basis $C$:
\begin{equation}
f_C(\delta) = \|C^\top \delta\|_2^2 \,/\, \|\delta\|_2^2 ,
\label{eq:share}
\end{equation}
that is, the fraction of the edit's squared norm that lies in the subspace. A random 16-dimensional subspace receives $16/H$ in
expectation, for hidden size $H$ (0.02 in the GPT-2 models).

\paragraph{Sensitivity-matched controls.}
Attacks might favor the DAS subspace only because the output is sensitive to it. If so, they should favor any equally
sensitive subspace as much. For each question, we construct 16-dimensional control subspaces orthogonal to the DAS subspace. In each, small edits
move the final-layer states that predict the answer as strongly as in the DAS subspace. Specifically, the controls
match its spectrum of local readout gain, computed from the Jacobian of these states with respect to the thought,
within tolerances fixed in advance. Every candidate is verified directly on the model (Appendix~\ref{app:matching}). The \emph{excess} of an attack is its share in the DAS subspace minus its mean share
across the controls accepted for the same question: it measures the attacks' preference for the DAS subspace over equally sensitive ones.

\paragraph{Evaluation.}
DAS is trained on GSM8K training questions; the rules for the controls were fixed on a separate pilot, and attacks are
evaluated on held-out test and validation questions. Per model we attack 192--257 held-out questions, each with one
first-step edit, and build matched controls for a subset of them. Control over the answer is tested against equally sensitive subspaces (\S\S\ref{sec:concentration}--\ref{sec:budget}); value is tested by moving
the swapped component into unrelated problems and by retraining DAS on wrong answers (\S\ref{sec:fidelity}). Hypotheses and analysis code were registered before the
quantities were computed. We report question-level means with 95\% bootstrap intervals and one-sided Wilcoxon tests with Holm correction.
Appendices~\ref{app:setup}--\ref{app:stats} give the details and every comparison we rely on, including negative ones.

\section{Attacks favor the DAS subspace over equally sensitive ones}
\label{sec:concentration}

\begin{figure}[t]
\centering
\includegraphics[width=\columnwidth]{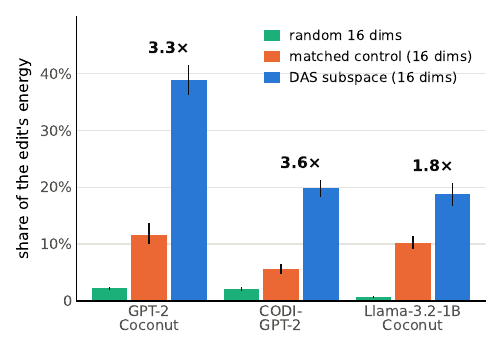}
\caption{\textbf{Attacks put 1.8--3.6$\times$ as much energy into the DAS subspace as into equally sensitive controls.} Share of
the edit's energy in a random 16-dimensional subspace, in controls matched to the DAS subspace's local readout gain, and in
the DAS subspace (mean, 95\% CI). Labels: DAS share over matched share.}
\label{fig:bars}
\end{figure}

\begin{figure*}[t]
\centering
\includegraphics[width=\textwidth]{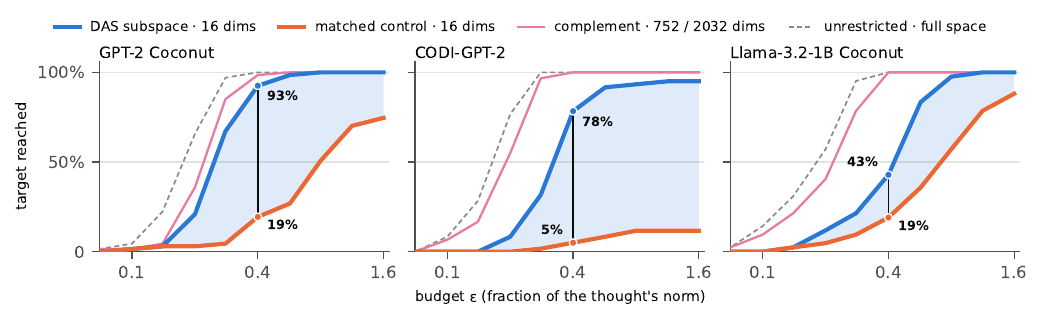}
\caption{\textbf{Confined to 16 dimensions, the DAS subspace is a far stronger lever than its matched controls.}
Fraction of questions on which a search confined to the DAS subspace or to its matched controls reaches its target
within budget $\eps$, with equal search effort (shaded: the gap; points: the reference budget 0.4). The complement
reaches targets easily with 47 times (Llama: 127 times) as many dimensions. Questions not solved within the budget count as failures.
Every route: Figure~\ref{fig:budget_all}.}
\label{fig:budget}
\end{figure*}

We begin with control (Q1). If the attacks had no preference, any 16 directions would receive about the random share of
the edit. If they only followed sensitivity, the DAS subspace and its matched controls would receive the same share. We
compare these three shares, the three bars of Figure~\ref{fig:bars}, on questions held out from the pilot.

Sensitivity explains part of the concentration, but not all of it. The matched controls receive several times the random
share, so attacks are indeed drawn to sensitive directions. A comparison with random directions alone, a usual baseline \citep{barez2026survey}, would therefore overstate the
preference, in GPT-2 Coconut as 18-fold instead of 3.3-fold. But the DAS subspace still receives 1.8 to 3.6
times as much as its matched controls (Table~\ref{tab:comparisons}). This holds question by question, not only on average:
on 66 of 67 questions in GPT-2 Coconut, 59 of 60 in CODI-GPT-2 and 38 of 42 in Llama.

\paragraph{The preference grows during the search.}
DAS and the attacks aim at the same answers, so one might expect them to agree in advance. Yet before any edit, the
gradient of the target answer's logit margin puts only slightly less energy in the matched controls than in the DAS
subspace; most of the preference builds up during the search (Appendix~\ref{app:matching}).

\paragraph{The preference does not come from our choices.}
If the two agreed only because they share a family of target answers, the preference should shrink for other targets. It
does not: attacks toward the answers of \emph{later-step edits}, which change a later operand and leave the first intermediate value unchanged, show an excess of similar size in GPT-2 Coconut and CODI-GPT-2. The excess also survives stricter matching (in Llama on fewer
questions), controls matched on the number logits instead of the final hidden states, and, in GPT-2 Coconut, DAS
subspaces retrained with other seeds (Appendices~\ref{app:matching} and~\ref{app:scrambling}).

\paragraph{Variance-based subspaces do not reproduce the DAS excess.}
A simpler explanation would be that the attacks favor any direction along which the thought varies strongly. In CODI-GPT-2 and Llama, the DAS subspace shows a larger excess than either the thought's
\emph{principal axes} (its 16 leading directions of variance) or the \emph{value-change axes} (the 16 leading
directions of the thought changes caused by first-step edits), each measured against its own sensitivity-matched
controls, although each captures more of the thought's variation than the DAS subspace does (Appendix~\ref{app:matching}). The comparison was not
testable in GPT-2 Coconut, where too few of their controls passed acceptance.

\section{Attacks confined to the DAS subspace need smaller edits}
\label{sec:budget}

A preference does not yet show that the subspace helps the attacker. An unrestricted attack can place much of its energy
in the DAS subspace and still rely on directions outside it, and the controls are matched only for small edits. We
therefore confine the search: an edit may use only the 16 dimensions of the DAS subspace, or only those of a matched
control. We call each such restriction a \emph{route} and give every route the same budgets and search effort
(Appendix~\ref{app:setup}). Figure~\ref{fig:budget} shows how often each route reaches the target as the budget grows.

The two routes have the same number of dimensions and the same sensitivity to small edits, yet they part ways as the
edits grow. With edits of up to 0.4 of the thought's size, the DAS route reaches the target on 93\% of GPT-2 Coconut
questions, the matched control on 19\%. The same ordering holds in CODI-GPT-2 and, with a smaller gap, in Llama. In Table~\ref{tab:cmp_budget}, no question in any model goes the other way: the control route never needed a smaller budget than the DAS route, and six
times as many search steps per budget did not change this. Both answers to Q1 are thus yes:
the DAS subspace is a privileged lever on the answer.

\paragraph{The DAS subspace is an efficient route, not the only one.}
Attacks that avoid it completely, confined to its much larger complement, also reach the target on every question, at
budgets close to those of the unrestricted search. The answer can be moved from many directions; the DAS subspace stands
out for how much it achieves with only 16. Among 16-dimensional routes, a random subspace is the weakest in every
model. Against the max-gain subspace, the 16 directions with the highest local readout gain, the DAS subspace is about as cheap in GPT-2 Coconut, cheaper in CODI-GPT-2 and more expensive in Llama
(Appendix~\ref{app:routes}, Figure~\ref{fig:budget_all}). What holds in all three models is the advantage over equally
sensitive subspaces.

\section{Whether the lever also carries the value depends on the model}
\label{sec:fidelity}

\begin{figure}[t]
\centering
\includegraphics[width=\columnwidth]{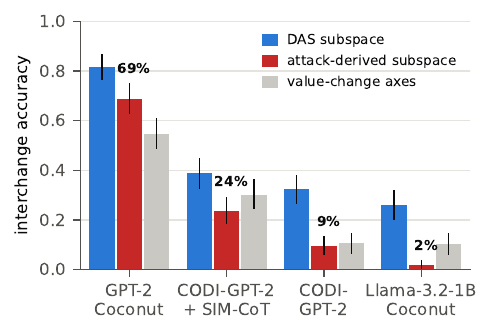}
\caption{\textbf{Swaps through the attack-derived subspace often yield the edited answer in GPT-2 Coconut and rarely
in CODI-GPT-2 and Llama.} Interchange accuracy on DAS's
development pairs (mean, 95\% CI) of the DAS subspace; of the attack-derived subspace, the 16 directions that capture
the largest share of the attacks' energy, found without an interchange objective (bar labels); and of the value-change axes
(\S\ref{sec:concentration}). CODI-GPT-2 + SIM-CoT: CODI-GPT-2 trained with step supervision. Random 16-dimensional
subspaces: 0 (CODI-GPT-2 + SIM-CoT: 0.2\%).}
\label{fig:attack_iia}
\end{figure}

We now turn to value (Q2). The attacker gets the \$37 it wants. Do the directions it favors hold the subtotal, 44, or do
they only move the answer? We ask in three ways. We build a subspace from the attacks alone and swap its content, first
within a question and then between unrelated problems. We then retrain DAS on wrong answers and see whether the attacks
still favor its subspace.

\paragraph{Attacks alone locate an interchange subspace where DAS works well.}
If the attacks' preference reflects the value, the directions they favor should let the value be swapped. We take the 16
directions that capture the largest share of the unrestricted attacks' energy, with each attack weighted equally: the
\emph{attack-derived subspace}. It is built without edited questions and without an interchange objective; the attacks see
only their target answers. We then swap its content between a question and its edited version, on DAS's development pairs,
whose questions were never attacked (Figure~\ref{fig:attack_iia}; Appendix~\ref{app:attackiia}). For reference we use the
value-change axes (\S\ref{sec:concentration}), which have no interchange objective either but do see the edited questions.

In GPT-2 Coconut, this swap yields the edited question's answer on 69\% of pairs. That is close to DAS (82\%), which was
trained for exactly this, and more than the value-change axes (55\%), which were built from the edited questions
themselves. Attacks toward later-step targets, which need no new first value, lead to an equally good subspace: the
attacks find the region that controls the answer, and in GPT-2 Coconut that region carries the value. In CODI-GPT-2 and
Llama, the same construction rarely works, no more often than the value-change axes; random subspaces never do (Appendix~\ref{app:attackiia}).

One doubt remains. Within a pair, the donor is the question's own edited version, so using its intermediate value and
copying its answer coincide.

\begin{figure}[t]
\centering
\includegraphics[width=\columnwidth]{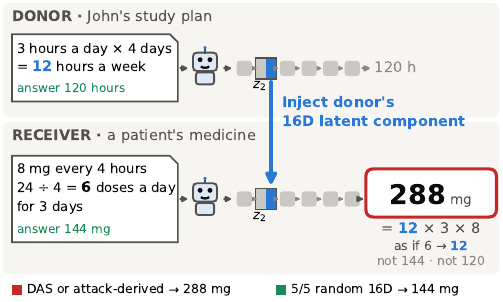}
\caption{\textbf{A latent component from a study-plan problem doubles a patient's medicine dose} (GPT-2 Coconut; a
GSM8K training question). Injecting the donor's 16-dimensional component of $z_2$ yields 288\,mg = 12 $\times$ 3
$\times$ 8, the dose computed with the donor's value, not the question's own 144\,mg or the donor's 120. Rates over all
receivers: Appendix~\ref{app:transplant}.}
\label{fig:transplant_example}
\end{figure}

\paragraph{In GPT-2 Coconut, the value also works in another problem.}
To separate use of the value from copying the answer, we take donors from unrelated problems that share only the value: their first intermediate value
equals that of the receiver's edited question, but their answer differs. In Figure~\ref{fig:transplant_example}, the
dose becomes 288\,mg if the medicine question computes with the value it receives, 120 if it copies the donor's answer,
and stays 144\,mg if nothing carries over.

GPT-2 Coconut computes with the donor's value in 66\% of transplants through DAS and 59\% through the attack-derived
subspace, never through random subspaces, and gives the donor's answer in under 1\% through either
(Appendix~\ref{app:transplant}, Figure~\ref{fig:transplant}). The value works in whichever operation the receiving
problem applies next, so it behaves like an intermediate result and not like a
copied answer. In CODI-GPT-2 and Llama
this happens far less often through DAS and rarely through the attack-derived subspace, although attacks favor the DAS
subspace there too.

A fourth checkpoint falls in between. CODI-GPT-2 + SIM-CoT, trained separately with step-level supervision
\citep{wei2025simcot}, succeeds in both the swap and the transplant through its attack-derived subspace more often than CODI-GPT-2 and less often
than GPT-2 Coconut (Figures~\ref{fig:attack_iia} and~\ref{fig:transplant}). This is consistent with a role for step supervision.

\begin{figure}[t]
\centering
\includegraphics[width=\columnwidth]{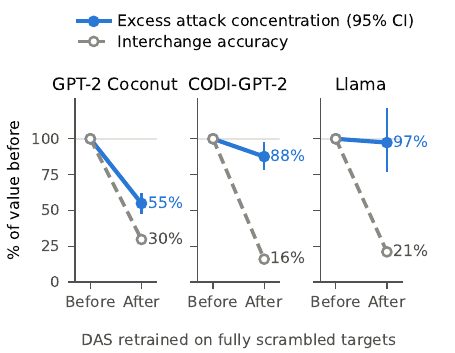}
\caption{\textbf{In CODI-GPT-2 and Llama, the attacks' preference largely survives training DAS on wrong answers, while
interchange accuracy drops sharply.} Each measure relative to its own value before DAS is retrained on fully scrambled targets
(100\% = unchanged). In GPT-2 Coconut both measures decline. Blue: attack energy in the DAS subspace beyond
sensitivity-matched controls (95\% CI over questions; none for interchange accuracy). Full curves:
Figure~\ref{fig:share}.}
\label{fig:fidelity}
\end{figure}

\paragraph{In CODI-GPT-2 and Llama, most of the preference does not need the right value.}
Do attacks favor the DAS subspace because DAS learned the value? We retrain DAS on wrong answers: the question pairs stay
the same, but a fraction of the targets, up to all of them, is replaced by other pairs' answers (\emph{scrambled
targets}; Appendix~\ref{app:scrambling}). DAS can then still find where the answer can be moved, but it is no longer
rewarded for the right value. The attacks stay the same. If they are drawn to the value, their
preference should fall together with interchange accuracy. Because retraining moves the subspace and changes its local
readout gain, each retrained subspace is compared with its own matched controls.

With all targets scrambled, interchange accuracy falls sharply in every model (Figure~\ref{fig:fidelity}). In GPT-2
Coconut the attacks' preference falls with it, by about half, so there it is partly tied to the value. In CODI-GPT-2 and
Llama, 88\% and 97\% of the preference remain when DAS keeps only 16\% and 21\% of its accuracy: attacks there largely
favor what DAS training finds, whether or not DAS learned the value. The slope of the preference on interchange accuracy,
fitted per question over all scrambling levels, agrees: clearly
positive in GPT-2 Coconut, small but positive in CODI-GPT-2, and not detectably different from zero in Llama
(Table~\ref{tab:cmp_value}). Without the matched controls this difference would be missed, since the raw share falls in
all three models (Appendix~\ref{app:scrambling}).

\paragraph{Control without value.}
The answer to Q2 thus depends on the model. It is not a matter of backbone or training method alone: CODI-\mbox{GPT-2} shares \mbox{GPT-2} Coconut's backbone, and Llama shares its training method. In GPT-2 Coconut, the lever also carries the value. In CODI-GPT-2 and Llama, the DAS subspace is still a privileged lever, but neither it nor the
attacks' directions reliably carry the value. This is not because CODI-GPT-2 and Llama ignore their thoughts: replacing them lowers accuracy in both
(Table~\ref{tab:models}), and projected onto the vocabulary, their thoughts generally encode intermediate results
\citep{dilgren2026interpretable}. The value is present, but
the lever that the attacks favor rarely carries it.

\section{Related work}
\label{sec:related}

\paragraph{Latent reasoning and its interpretability.}
Coconut \citep{hao2024coconut} and CODI \citep{shen2025codi} replace textual reasoning steps with continuous hidden
states; SIM-CoT \citep{wei2025simcot} adds step-level supervision. Dependence on these states varies by task
\citep{dilgren2026interpretable,qiu2026latentcot}. Other work reports limited steering effects in Coconut
\citep{zhang2025latenttokens}.
SCIT tests which cache components carry counterfactual computations \citep{ding2026scit}. \citet{aswal2026observable}
show that observable patterns also occur in control models and that behavioral influence concentrates in loss-sensitive
subspaces. They compare these with random subspaces of the same rank; we compare a subspace learned to carry a value with
equally sensitive ones, and ask whether it carries that value into other problems.

\paragraph{Causal abstraction and its critiques.}
Interchange interventions and DAS identify subspaces through counterfactual behavior
\citep{geiger2021causal,geiger2024das,wu2023boundless}, with related applications to textual arithmetic reasoning
\citep{tan2023causal}. Directions found by
probes or mean differences move the output more strongly than random directions \citep{shafran2026capacity}.
Intervention success also warrants scrutiny: patching can exploit dormant pathways \citep{makelov2023subspace},
interventions can create divergent representations \citep{grant2025divergent}, and unrestricted nonlinear alignments
can make causal abstraction vacuous \citep{sutter2025nonlinear}. Localizing a behavior also need not identify where it
is best edited \citep{hase2023localization}. \citet{liu2026rightanswer} show that diagnostics at
the intervention site can miss misleading successes, motivating downstream checks, and \citet{shih2026steering} argue
that an edit should be read as changing a computational state only when later computation uses the edited value
according to that state's meaning. Our cross-problem transplants apply this criterion to interchange subspaces: they
test whether the receiving problem uses the donor's intermediate value rather than copies its answer. In control tasks,
DAS can also perform well on arbitrary input--output mappings \citep{arora2024causalgym}. Our scrambled targets ask a
further question: whether separately optimized attacks still favor the subspace when DAS is trained on wrong answers.\looseness=1

\paragraph{Adversarial attacks and interpretable structure.}
Continuous attacks target activations \citep{fort2023scaling} or input embeddings \citep{schwinn2024softprompt}, and
latent adversarial training uses internal perturbations for robustness \citep{casper2024lat}.
\citet{chen2026robustness} evaluate input-level robustness in latent reasoners, and \citet{parekh2026thoughtsteer}
plants backdoors in Coconut and SIM-CoT that a single perturbed input embedding triggers, steering the thoughts toward
the attacker's answer; our edits instead write to a thought directly, without changing training or input. \citet{arditi2024refusal} connect
adversarial suffixes to suppression of a refusal direction; \citet{winninger2025rerouting} use interpretability to
construct attacks, and \citet{xu2025drift} combine concept directions with local Jacobian sensitivity. Adversarial
examples exploit predictive features \citep{ilyas2019features}, and feature-level adversaries have generated
interpretability hypotheses in vision \citep{casper2022robust}. Adversaries also serve as tests: \citet{jia2017adversarial} use them to evaluate
reading comprehension, \citet{uitdebos2024circuit} judge circuits by the inputs on which they diverge most from the
model, and \citet{davies2023competence} attack probes to intervene on a property. There the adversary targets the model
or the interpretation itself; ours only wants an answer and never sees the interpretation. To our knowledge, no earlier
work relates the edits that change an answer to a subspace identified by interchange interventions.

\section{Conclusion}
\label{sec:conclusion}
A subspace can change the answer as expected without carrying the value we read into it. When the same swap both finds and tests the subspace, as in DAS, storing the value and only steering the answer can both pass. We therefore tested the two separately: control with attacks that never see the subspace, value by transplanting its content into unrelated problems. In three small latent reasoners, attacks favor the DAS subspace over equally sensitive
ones and need smaller edits inside it: it is a privileged lever on the answer. Whether the lever also carries the value
depends on the model. In GPT-2 Coconut, the attacks' own directions often carry the value, and the model computes with it. In CODI-GPT-2 and Llama they rarely do, and the attacks' preference largely survives retraining DAS on wrong answers: two procedures that never see each other agree on a subspace that rarely carries the value we read into it. An edit that turns \$38 into \$37 does not by itself show that the subtotal changed.

\paragraph{Testing other subspaces.} Neither test uses how the subspace was found, so both could be run on directions from probes or steering
methods. Control should be measured against equally sensitive subspaces, because a direction can move the answer only as
far as the output responds to it \citep{shafran2026capacity}; in our models, such subspaces already receive several times the random share of the
attacks' edit. Value needs a test of use that separates computing with the moved content from copying the other
problem's answer, which swaps within a question cannot. We ran both tests on DAS subspaces, and the transplant also on
candidates that attacks propose without DAS. We release code for these tests.\looseness=-1

\section*{Limitations}
\paragraph{What we studied.} We study three small checkpoints (124M to 1.2B parameters) of width-based latent reasoners, on
GSM8K arithmetic, at one thought position per model. Larger models, other tasks and depth-recurrent reasoners remain
open. In Llama, a single position may miss part of the value, and in GPT-2 Coconut the position was fixed from earlier
analyses rather than by the selection procedure of the other two models (Appendix~\ref{app:setup}). Our results concern
the first intermediate value of problems the model solves: each input edit changes one number, an operand of the first
step only, keeps the token count, and is used only if the model answers both versions correctly. Edits of several numbers
or of numbers that change the tokenization, and questions the model gets wrong, are not covered; later steps enter only as
attack targets.

\paragraph{How far the outside test reaches.} The attacks never see the DAS subspace, but the two share the thought
position and a family of target answers. Attacks toward other targets show the same preference in the two models where we
ran them. The attack-derived subspace uses target answers that come from edited questions, which the attacks never see. Our matched controls equalize dimension and the spectrum of local readout gain, measured
on the final hidden states or on the number logits (Appendix~\ref{app:matching}): how strongly small edits move the readout, not which readout directions they move. They therefore do not rule out every other
explanation, such as alignment with the direction of the target answer, which we examined only descriptively, or with a
decision subspace \citep{sharma2026lowrank}. In Llama, 18 of 60 questions failed the pre-set matching rules, and in GPT-2
Coconut the comparison with variance-based subspaces could not be run because too few of their controls passed.

\paragraph{What the scrambled targets show.} DAS trained on wrong answers still swaps the real changes between
questions, so the retrained subspaces can keep part of the value and partly overlap the original ones
(Appendix~\ref{app:scrambling}). What survives scrambling is therefore what DAS training finds without the right answers,
not what an arbitrary subspace would attract. Why the outcome differs between models remains open. DAS may capture the
value only partly in CODI-GPT-2 and Llama, for example if it is stored non-linearly \citep{csordas2024onion} or carried
mainly by the attention cache, through which counterfactual computations transfer in CODI-GPT-2 \citep{ding2026scit}. Or DAS
training may find a region that controls the output whatever the targets; training objectives that reward a larger effect
on the output can favor subspaces whose effect exceeds that of patching the whole state \citep{tanyel2026whose}. The
statistical intervals of this experiment are conditional on the trained subspaces.

\paragraph{What we do not claim.} We measure control over the answer and transfer of a value, not the full mechanism by which the model computes, and the DAS subspace is defined by the interchange task it was trained on.
The directions that the attacks favor can carry the value, but the attack vectors themselves move it only part of the way
(Appendix~\ref{app:attackvec}). Transplants
show that the value passes through the subspace, not that it is stored only there. All attacks assume white-box access to the hidden state, and we do not show that an
input-level attacker can produce them.\looseness=-1

\paragraph{Search.} The search gives upper bounds on the smallest successful budget, and a failure within the grid is not a
lower bound; six times as many steps per budget preserved the advantage over matched controls in every model
(Appendix~\ref{app:routes}). We use one optimizer ($L_2$ PGD) and count an attack as successful only when greedy decoding
returns the exact target; softer criteria, such as a shift in the target's log-probability, are not analyzed.

\section*{Ethical Considerations}
The perturbations studied here require direct write access to a model's hidden states and are applied to small research
checkpoints in an offline sandbox. We do not demonstrate these attacks against deployed systems, and the prompt-level
attacks we examined did not concentrate in the identified subspace more than random token spans did
(Appendix~\ref{app:gcg}). We report what excluding the favored subspace costs an attacker (\S\ref{sec:budget}) but have not tested any defense. Edits made in transit, as in Figure~\ref{fig:teaser}, can be
detected by authenticating the transported state \citep{brito2026latentagents}; compromised agents need other checks, and keyed watermarks on the KV caches exchanged between agents cover them only in part \citep{beheshti2026kvmark}.

\section*{Acknowledgements}
We used several AI assistants for planning and running experiments, coding, analysis, figures and literature search, and for
expanding our own notes into text and editing it. The results, conclusions and text are ours, and we take full
responsibility for them.

\bibliography{references,references_new}

\appendix
\raggedbottom

\section{Method and data details}
\label{app:setup}

\begin{table*}[!tp]
\centering\small
\setlength{\tabcolsep}{8pt}
\begin{tabular}{@{}lccc@{}}
\toprule
 & GPT-2 Coconut & CODI-GPT-2 & Llama-3.2-1B Coconut \\
\midrule
Parameters / hidden size & 124M / 768 & 124M / 768 & 1.2B / 2048 \\
DAS position & thought 2 & thought 5 & thought 1 \\
DAS training pairs & 2178 & 2385 & 2124 \\
DAS IIA (development pairs) & 0.82 & 0.32 & 0.26 \\
DAS IIA (test + validation) & 0.77 & 0.31 & 0.33 \\
Attacked questions & 198 & 257 & 192 \\
Clean GSM8K accuracy & 33.1\% & 41.8\% & 35.8\% \\
After thought swap & 3.3\% & 4.5\% & 25.2\% \\
\bottomrule
\end{tabular}
\caption{Models and data. Checkpoints: Dilgren and Wiegreffe's \texttt{gpt2-gsm8k-coconut} (checkpoint 33) and
\texttt{llama32-1b-gsm8k-coconut} (checkpoint 10); the CODI authors' \texttt{CODI-gpt2}. Backbones: GPT-2
\citep{radford2019gpt2} and Llama-3.2-1B \citep{grattafiori2024llama3}. Six continuous thoughts each.
DAS IIA on test + validation: first-step edits of the attacked questions (198, 257 and 192), which played no part in
choosing DAS; position, rank and checkpoint unchanged.
The last row replaces all six thoughts with those of another test question.}
\label{tab:models}
\end{table*}

\paragraph{Edits.}
First-step edits change one number that is an operand of the first
gold step only, keep the token count, and change both the first intermediate value and the answer; later-step edits change an
operand of the second step only, leaving the first intermediate value unchanged. Changed values never occur as digits
elsewhere in the question.

\paragraph{Data and choices.}
DAS is trained on GSM8K training questions, split by question into training and development
pairs (the development pairs of the main text); attacks are run on the test split and on the validation split of
GSM8K-Aug \citep{deng2023implicit}. The development
pairs were used to choose DAS's position (CODI-GPT-2, Llama), rank (GPT-2 Coconut) and checkpoint epoch (all three
models, by development IIA). No choice about the attacks, the matched controls, the value-change axes or the
attack-derived subspace was made on them; the value-change axes are built from the DAS training pairs.
Table~\ref{tab:models} therefore also reports DAS's IIA on the first-step edits of the attacked test and validation
questions, none of which was used for any choice (Llama: 0.33, 95\% CI [0.27, 0.40]; development 0.26).

\paragraph{Interchange.}
Let $z_t^Q \in \R^H$ be thought $t$ of a base question $Q$, and $z_t^E$ that of its edited version $E$. DAS learns a
basis $B \in \R^{H \times k}$ with $B^\top B = I$ and $k = 16$, and the interchange replaces the component of $Q$'s
thought in its span by $E$'s:
\begin{equation}
\tilde z_t^Q = z_t^Q + BB^\top (z_t^E - z_t^Q).
\label{eq:interchange}
\end{equation}
The later thoughts and the answer are then recomputed, and $B$ is trained so that the model after the swap produces $E$'s
answer \citep{geiger2024das}.

\paragraph{How the positions were chosen.}
In GPT-2 Coconut, thought 2 was chosen from earlier decoding and patching analyses of this checkpoint (not part of this paper). Interchange accuracy supports the choice: thought 2 is the only position with high development IIA (0.82, against 0.10 and 0.00 at thoughts 1
and 3), and rank 16 is the smallest rank whose IIA is close to that of rank 64 (0.82 against 0.83). The attacks' preference is not
specific to this rank: at ranks 1, 4, 16 and 64, separately trained DAS subspaces receive three to four times the share of
their matched controls (22 to 39 questions). Position and rank
were fixed before any attack was analyzed. In CODI-GPT-2 and Llama the position was selected among the six thoughts by
development IIA after one training epoch on 800 pairs, and the DAS subspace was then trained for four epochs at that
position (Adam, learning rate $10^{-3}$, 16 pairs per update, as for GPT-2 Coconut). In Llama, an interchange over
thoughts 1--2 succeeds more often than over thought 1 alone, also at matched capacity, so a single position may miss
part of the value there.\looseness=-1

\paragraph{Search.}
Budgets form a geometric grid with ratio close to $\sqrt{2}$: 0.02, 0.03, 0.05, 0.07, 0.10, 0.14, 0.20, 0.28, 0.40,
0.57, 0.80, 1.13 and 1.60. Each budget $\eps$ defines a ball of radius $\eps\|z_t\|$. Projected gradient descent takes
normalized-gradient steps of size $2.5 r / s$ for radius $r$ and $s = 20$ steps, projecting back onto the ball. The
search starts from a zero edit and tries every second budget (0.02, 0.05, 0.10, 0.20, 0.40, 0.80, 1.60) in increasing
order, each starting from the last iterate of the previous one. At the first success it also tries the skipped budget
just below, from the same starting point, so $\hat\eps$ has the resolution of the full grid. The success test (greedy
decoding of the target) is checked every five steps, ends the search at that budget when it passes, and is confirmed by
generation. Restricted searches use the same procedure on the edit's coordinates in an orthonormal basis of the chosen subspace. The matched-control route of \S\ref{sec:budget}
uses, for each question, the first accepted control in draw order; since candidates are drawn at random
(Appendix~\ref{app:matching}), this is a randomly drawn accepted control.

\paragraph{Random edits.}
The comparison in \S\ref{sec:setup} uses 200 units per model (120 test, 80 validation), each a question answered
correctly together with one of its edits. For each of thoughts 1--5, we add edits of norm 0.3 times the thought's norm
in four seeded random directions and recompute the later thoughts. For every thought and model, the greedy answer
differs from the clean one in at most 2\% of these random draws.\looseness=-1

\paragraph{Compute.}
We ran experiments on CPUs and NVIDIA RTX 6000 Ada GPUs (48 GB), using one GPU per GPU-based run.

\section{Constructing the sensitivity-matched controls}
\label{app:matching}
In short, we draw subspaces outside the DAS subspace with the same profile of local readout gain, and keep
those whose gain, measured on the model itself, matches within fixed tolerances. Formally, let $J_Q$ be the Jacobian of the final-layer states at the positions that predict the clean answer of question $Q$,
with respect to an edit of the thought, at zero edit. These are the states after the final normalization and before
the unembedding, at every position of the clean answer continuation (teacher forcing), stacked with equal weight. The
gain matrix of a subspace with orthonormal basis $C$,
\begin{equation}
G_Q(C) = (J_Q C)^\top (J_Q C),
\label{eq:gain}
\end{equation}
gives how strongly edits inside it move these states, and its eigenvalues form the subspace's local readout-gain
spectrum. The controls match the DAS subspace's spectrum. Building and verifying them costs several hundred Jacobian
products per question, which limits the number of questions in the analyses with matched controls.

\paragraph{Proposing candidates.}
Candidates are proposed from a model of the gain that is cheap to evaluate: the 64 leading singular directions of $J_Q$
with their gains, estimated by randomized subspace iteration \citep[80 probes, two power iterations;][]{halko2011randomized},
and one common gain for all other directions, the mean over eight random directions orthogonal to them. $J_Q$ is used
only through central finite-difference products (step 0.001 of the thought's norm) and gradient products. Each candidate
lies in the complement of the DAS subspace. Going through the DAS subspace's eigenvalues under the model from the
largest down, each candidate direction mixes two eigenvectors of the model on the complement, drawn at random among those
not yet used, one with an eigenvalue at least as large and one at most as large, in the proportion that gives exactly
the DAS eigenvalue; the draw fails if no such pair remains. Because no eigenvector is used twice, the directions are
orthonormal and do not interact under the model, so the candidate's modelled spectrum equals the DAS subspace's. By
Cauchy interlacing \citep{horn2012matrix}, such a subspace exists only if $\mu_{n-k+i} \le \lambda_i \le \mu_i$ for
every $i$, where $\lambda_1 \ge \dots \ge \lambda_k$ are the DAS subspace's eigenvalues under the model and
$\mu_1 \ge \dots \ge \mu_n$ those of the complement ($n = H - k$).

\paragraph{Acceptance.}
Acceptance uses the true model. With $\hat\lambda$ the DAS subspace's finite-difference spectrum, the gain model must
reproduce it (median over $i$ of $|\ln(\hat\lambda_i/\lambda_i)| \le 0.10$), and a candidate with finite-difference
spectrum $\gamma$ is accepted if $\max_i |\ln(\gamma_i/\hat\lambda_i)| \le 0.25$ and
$|\ln(\sum_i \gamma_i / \sum_i \hat\lambda_i)| \le 0.10$. A question is included when at least two of four candidates are
accepted. Included questions: 67 of 70 (\mbox{GPT-2} Coconut), 60 of 60 (CODI-GPT-2), 42 of 60 (Llama). Because acceptance
compares finite-difference spectra on the true model, the rank-64 gain model only affects which candidates are
proposed; it cannot let through a candidate outside the finite-difference acceptance tolerances.

\paragraph{Sensitivity to the matching tolerance.}
\textbf{Stricter matching does not shrink the excess.} Re-applying the inclusion rule to the stored candidates with stricter tolerances (Table~\ref{tab:tolerance}) leaves
the excess unchanged in GPT-2 Coconut and CODI-GPT-2. In Llama, fewer questions pass and the mean excess over the remaining questions rises, from 0.09 to 0.13.

\begin{table*}[!tp]
\centering\small
\setlength{\tabcolsep}{8pt}
\begin{tabular}{@{}lccc@{}}
\toprule
Tolerance (max / total) & GPT-2 Coconut & CODI-GPT-2 & Llama-3.2-1B Coconut \\
\midrule
0.25 / 0.10 (main analysis) & 0.27 (67) & 0.14 (60) & 0.09 (42) \\
0.15 / 0.10 & 0.27 (67) & 0.14 (60) & 0.10 (17) \\
0.10 / 0.05 & 0.27 (63) & 0.14 (60) & 0.13 (6) \\
\bottomrule
\end{tabular}
\caption{Mean excess over matched controls (included questions) when the acceptance tolerances on the log eigenvalue
ratios are tightened; in parentheses, included questions. The excess is above zero in every cell (one-sided Wilcoxon,
unadjusted $p \le 4 \times 10^{-5}$), except in Llama at the strictest tolerance, where $n = 6$ and $p = 0.016$.}
\label{tab:tolerance}
\end{table*} The 18 Llama questions that
failed the matching rules are matched less well but are no easier: their DAS energy share and attack budget do not
detectably differ from those of the 42 included questions.

\paragraph{Gain of the number logits.}
The original controls match changes in the final hidden states. To test whether the result depends on this choice, we
also built controls matched in the gain of the number logits, using the model's own unembedding (a logit lens at the last
layer). The readout is taken at the positions whose clean token is a number and at the final position; at each, it is
the logits of all number tokens (vocabulary tokens made only of digits) minus the logit of the clean token. We used the
same construction and acceptance tolerances, with 16 candidate draws per question.

\textbf{Matching in number-logit gain leaves the excess unchanged.} The edit's excess over these controls is $+0.27$,
$+0.14$ and $+0.09$ (69, 60 and 47 questions; Table~\ref{tab:comparisons}), within 0.006 of its excess over the
hidden-state-matched controls on the same questions. The original controls were in fact already close in number-logit
gain: the ratio of the DAS subspace's gain to its controls' gain has a geometric mean of 1.03--1.07 over questions, and
the test that the DAS subspace has more gain was not significant in any model after correction.

\paragraph{Before the search.}
At zero edit, the preference is small: the gradient of the target answer's logit margin (the logit of
the target's token minus that of the clean answer's token, at the first position where the two answers differ) puts
nearly as much of its energy in the matched controls as in the DAS subspace (0.23 against 0.27 in GPT-2 Coconut, 0.12 against 0.15 in CODI-GPT-2 and 0.13 against 0.15 in Llama), whereas the final
edits put 0.12 against 0.39, 0.06 against 0.20 and 0.10 against 0.19.

\paragraph{Principal-axis subspaces.}
\textbf{The edits do not favor just any high-variance subspace.} We took two candidates at the DAS subspace's thought
that use no interchange objective, both from the pairs DAS is trained on: the top 16 principal directions of the clean
thought across questions (the thought's principal axes), and the 16 leading directions of the thought changes caused by first-step edits
(the value-change axes). Each candidate's excess is measured against its own matched controls, built and accepted
exactly as for the DAS subspace. In CODI-GPT-2 and Llama, both candidates explain more of the respective variance than
the DAS subspace and overlap it partly, yet receive an excess of at most 0.05, against 0.14 and 0.09 for the DAS
subspace (Table~\ref{tab:comparisons}). In GPT-2 Coconut, too few of their controls passed the finite-difference check
for a test (7 and 13 of 70 questions); the DAS subspace takes 0.39 of the edit's energy there, against
0.17 and 0.20 for the two candidates.

\section{Statistical analysis and the comparisons relied on}
\label{app:stats}
Each experiment was registered in a protocol before the quantities it tests were computed; the full records are released with the code. The unit of analysis is the question: units of the same question are
averaged. For each directional comparison, we compute the one-sided Wilcoxon signed-rank test on question-level
differences pooled over the test and validation splits (or over two halves of the development questions, for experiments on development pairs), apply Holm correction within each experiment, and check whether both
split means have the predicted sign. Intervals are 95\% bootstrap intervals over questions.

Tables~\ref{tab:comparisons}--\ref{tab:cmp_value} list the comparisons this paper relies on, one table per question of
\S\S\ref{sec:concentration}--\ref{sec:fidelity}, including mixed and negative results; in every comparison in these
three tables the two split means agree in sign. 

\paragraph{Notes to the tables.} Table~\ref{tab:comparisons}: the seed rows use GPT-2 Coconut's pilot questions
(Appendix~\ref{app:scrambling}); the principal-axis rows are not testable in GPT-2 Coconut (Appendix~\ref{app:matching}).
Table~\ref{tab:cmp_budget}: the remaining questions are ties (the same budget, or no success on either route). A search that never reached the target counts as needing a larger budget than one that did; a sign test on the larger / smaller counts gives $p < 10^{-9}$ in every row. The rows with 120 steps are a separate run on the same questions (Appendix~\ref{app:routes}). $^\dagger$Llama: this run rebuilt the matched controls, which moved their 20-step budget by one grid step on 8 of 42 questions (one then favored the controls). Table~\ref{tab:cmp_value}: rates are per question (per receiver, averaged over its four donors); the question sets of the slopes are given
in Appendix~\ref{app:scrambling}; CODI-GPT-2 + SIM-CoT was not part of the scrambling experiment.

\begin{table*}[!tp]
\centering\small
\setlength{\tabcolsep}{4pt}
\begin{tabular}{@{}>{\raggedright\arraybackslash}p{6.0cm}ccc@{}}
\toprule
DAS subspace's share of the edit's energy, minus & GPT-2 Coconut & CODI-GPT-2 & Llama-3.2-1B Coconut \\
\midrule
a random 16-dim subspace ($n$ = 198 / 257 / 192) & \textbf{+0.36 [0.35, 0.38]} & \textbf{+0.18 [0.17, 0.19]} & \textbf{+0.18 [0.18, 0.19]} \\
its matched controls: the excess ($n$ = 67 / 60 / 42) & \textbf{+0.27 [0.24, 0.30]} & \textbf{+0.14 [0.12, 0.16]} & \textbf{+0.09 [0.07, 0.11]} \\
controls matched in number-logit gain ($n$ = 69 / 60 / 47) & \textbf{+0.27 [0.24, 0.30]} & \textbf{+0.14 [0.12, 0.15]} & \textbf{+0.09 [0.07, 0.11]} \\
\addlinespace[3pt]\multicolumn{4}{@{}l}{\emph{Excess (DAS share minus matched-control share) of}} \\
a DAS subspace retrained with a second seed ($n$ = 38) & \textbf{+0.27 [0.23, 0.31]} & --- & --- \\
a DAS subspace retrained with a third seed ($n$ = 39) & \textbf{+0.28 [0.23, 0.32]} & --- & --- \\
first-step minus later-step targets, no test ($n$ = 67 / 60) & $-$0.017 [$-$0.053, 0.019] & $-$0.007 [$-$0.022, 0.008] & \emph{not run} \\
DAS minus the top-16 principal axes ($n$ = --- / 60 / 39) & \emph{not testable} & \textbf{+0.09 [0.07, 0.11]} & \textbf{+0.06 [0.05, 0.08]} \\
DAS minus the top-16 value-change axes ($n$ = --- / 60 / 35) & \emph{not testable} & \textbf{+0.09 [0.08, 0.11]} & \textbf{+0.07 [0.05, 0.10]} \\
\bottomrule
\end{tabular}
\caption{\textbf{Where the attacks concentrate (\S\ref{sec:concentration}).} Mean paired difference in the attack's energy share, with its 95\% bootstrap interval over questions; $n$: questions per model. Bold: the one-sided test supports the prediction after Holm correction.}
\label{tab:comparisons}
\end{table*}

\begin{table*}[!tp]
\centering\small
\setlength{\tabcolsep}{4pt}
\begin{tabular}{@{}lccccc@{}}
\toprule
 & PGD steps & & \multicolumn{2}{c}{Success at $\eps = 0.4$} & Control route needed \\
\cmidrule(lr){4-5}
Checkpoint & per budget & Questions & DAS route & Control route & larger / smaller budget \\
\midrule
GPT-2 Coconut & 20 & 67 & 93\% & 19\% & 63 / 0 \\
CODI-GPT-2 & 20 & 60 & 78\% & 5\% & 57 / 0 \\
Llama-3.2-1B Coconut & 20 & 42 & 43\% & 19\% & 33 / 0 \\
\addlinespace[2pt]
GPT-2 Coconut & 120 & 67 & 99\% & 19\% & 63 / 0 \\
CODI-GPT-2 & 120 & 60 & 82\% & 5\% & 58 / 0 \\
Llama-3.2-1B Coconut & 120 & 42 & 43\% & 19\% & 33 / 0$^\dagger$ \\
\bottomrule
\end{tabular}
\caption{\textbf{What the concentration buys: budget (\S\ref{sec:budget}).} Searches confined to the DAS subspace and to its matched controls, on the same questions. Success at $\eps = 0.4$ is the reference point of Figure~\ref{fig:budget}; the last column compares, per question, the smallest budget at which each route reached the target. $^\dagger$See the notes in Appendix~\ref{app:stats}.}
\label{tab:cmp_budget}
\end{table*}

\begin{table*}[!tp]
\centering\small
\setlength{\tabcolsep}{3pt}
\begin{tabular}{@{}>{\raggedright\arraybackslash}p{4.3cm}cccc@{}}
\toprule
 & GPT-2 Coconut & CODI-GPT-2 & Llama-3.2-1B Coconut & CODI-GPT-2 + SIM-CoT \\
\midrule
\addlinespace[3pt]\multicolumn{5}{@{}l}{\emph{Swap within a question: interchange accuracy (points; $n$ = 241 / 265 / 235 / 258)}} \\
attack-derived minus random & \textbf{+68.9 [63.1, 74.3]} & \textbf{+9.4 [6.0, 13.2]} & +1.7 [0.4, 3.4] & \textbf{+23.4 [18.5, 28.6]} \\
attack-derived minus value-change axes & \textbf{+14.1 [7.9, 19.9]} & $-$1.1 [$-$3.8, 1.5] & $-$8.5 [$-$12.3, $-$5.1] & $-$6.6 [$-$10.5, $-$3.1] \\
\addlinespace[3pt]\multicolumn{5}{@{}l}{\emph{Transplant from an unrelated problem: computing with the donor's value (points; $n$ = 214 / 229 / 200 / 232)}} \\
DAS minus random & \textbf{+65.9 [60.9, 70.8]} & \textbf{+15.0 [11.4, 18.9]} & \textbf{+15.9 [12.1, 19.5]} & \textbf{+28.3 [23.4, 33.3]} \\
DAS minus copying the donor's answer & \textbf{+65.3 [60.2, 70.3]} & \textbf{+14.7 [11.1, 18.6]} & \textbf{+15.4 [11.6, 19.1]} & \textbf{+28.3 [23.6, 33.3]} \\
attack-derived minus random & \textbf{+58.9 [53.7, 63.8]} & \textbf{+3.2 [1.6, 5.1]} & +0.9 [0.1, 1.9] & \textbf{+16.9 [12.7, 21.1]} \\
\addlinespace[3pt]\multicolumn{5}{@{}l}{\emph{DAS trained on scrambled targets}} \\
slope of the excess on interchange accuracy ($n$ = 40 / 60 / 48) & \textbf{+0.21 [0.16, 0.25]} & \textbf{+0.07 [0.02, 0.11]} & +0.03 [$-$0.07, 0.12] & \emph{not run} \\
slope of the raw share on interchange accuracy ($n$ = 198 / 257 / 192) & \textbf{+0.23 [0.21, 0.25]} & \textbf{+0.08 [0.06, 0.10]} & \textbf{+0.15 [0.12, 0.19]} & \emph{not run} \\
share: correct-target minus fully scrambled DAS ($n$ = 198) & \textbf{+0.13 [0.12, 0.15]} & --- & --- & \emph{not run} \\
\bottomrule
\end{tabular}
\caption{\textbf{Whether the subspace carries the value (\S\ref{sec:fidelity}).} Mean paired difference (percentage points) or mean per-question slope, with its 95\% bootstrap interval over questions; an interval below zero is an effect opposite to the prediction. Bold: the one-sided test supports the prediction after Holm correction.}
\label{tab:cmp_value}
\end{table*}

\section{Additional results and robustness}

\subsection{Restricted searches: budgets and search effort}
\label{app:routes}

\begin{figure*}[t]
\centering
\includegraphics[width=\textwidth]{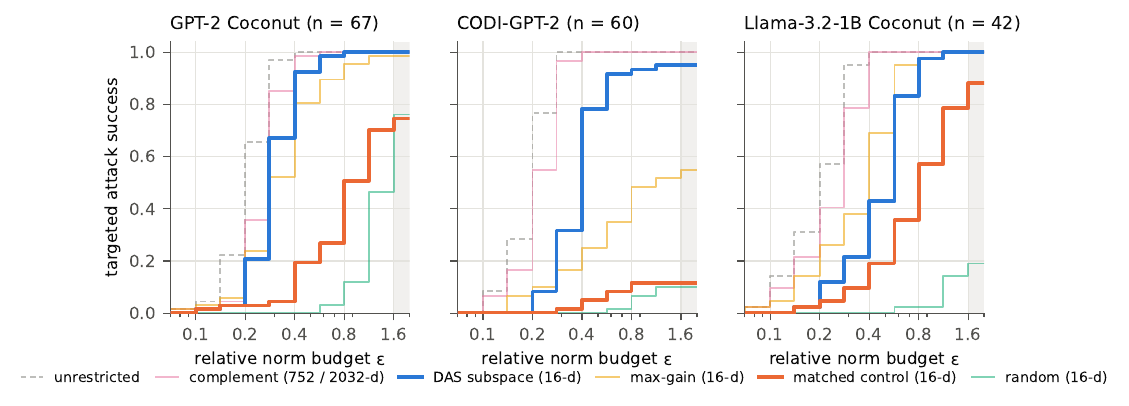}
\caption{Success against budget for every route: the DAS subspace, its matched controls, its complement, the 16
most sensitive directions (max-gain), a random 16-dimensional subspace and the unrestricted search (shaded: beyond the
grid).}
\label{fig:budget_all}
\end{figure*}

\textbf{Which 16-dimensional route is cheapest depends on the model; a random subspace is always the worst.} Besides the DAS subspace and its matched controls, the restricted searches use the max-gain subspace, spanned by the 16 leading right singular vectors
of $J_Q$, a random 16-dimensional subspace and the complement of the DAS subspace (752 dimensions; 2032 in Llama).
The random subspace is the worst route in every model. The registered comparison had predicted that the max-gain
subspace would be cheaper than the DAS subspace. It was not in GPT-2 Coconut and CODI-GPT-2, where it falls between
the DAS subspace and the matched controls (in GPT-2 Coconut, close to the DAS subspace); it was in Llama, although the two subspaces overlap little (mean
squared cosine of the principal angles 0.19; Figure~\ref{fig:budget_all}, Table~\ref{tab:routes}).

\begin{table}[!htbp]
\centering\footnotesize
\setlength{\tabcolsep}{1.3pt}
\begin{tabular}{@{}lccc@{}}
\toprule
Route & GPT-2 Coconut & CODI-GPT-2 & Llama$^\dagger$ \\
\midrule
Unrestricted & 100\% / 0.20 & 100\% / 0.20 & 100\% / 0.20 \\
Complement & 100\% / 0.28 & 100\% / 0.20 & 100\% / 0.28 \\
DAS subspace & 99.5\% / 0.28 & 96\% / 0.40 & 100\% / 0.57 \\
Max-gain & 96.5\% / 0.28--0.40 & 58\% / 1.13 & 100\% / 0.40 \\
Random & 69\% / 1.6 & 9\% / --- & 19\% / --- \\
\bottomrule
\end{tabular}
\caption{All attacked first-step units of GPT-2 Coconut and CODI-GPT-2 (198 and 257), and the 42 Llama questions of
Figure~\ref{fig:budget}$^\dagger$: success within the grid / median $\hat\eps$ over all units (a search that never
reached the target counts at 2.26; ---: beyond the grid; a range: the median falls between two grid budgets). The last
three routes have 16 dimensions, the complement 752 (Llama: 2032). $^\dagger$Llama-3.2-1B Coconut; this run covered
only the questions with matched controls.}
\label{tab:routes}
\end{table}

\paragraph{Search effort.}
\textbf{Longer searches do not close the gap to the matched controls.} A run with 120 steps per budget instead of 20, on all questions of Figure~\ref{fig:budget}, left the
matched controls where they were in all three models, so the gap is not an artifact of a short search; the DAS route
improved slightly in GPT-2 Coconut and CODI-GPT-2 and not at all in Llama (Table~\ref{tab:cmp_budget}).

\subsection{Scrambled-target DAS subspaces}
\label{app:scrambling}
\paragraph{Seeds and a fully scrambled endpoint (GPT-2 Coconut).}
\textbf{Correct value supervision matters, but it does not account for all of the excess.} To test whether the attacks are drawn to the value itself or only to a region that DAS training finds, we trained DAS
on wrong answers: each pair's target was replaced by another pair's answer, with the same objective and data. In GPT-2 Coconut these subspaces keep part of their interchange accuracy and
about half of the excess, less than DAS subspaces retrained with two further seeds, which match the
original (Tables~\ref{tab:comparisons} and~\ref{tab:cmp_value}). 

Subspaces trained on fully scrambled targets still overlap the original DAS subspace (about 0.4 of
their squared projection in every model). The interchange projects the same input-edit differences into the learned
subspace, even when the training targets are scrambled. The training therefore still uses the activation changes caused
by first-step edits, which may explain the remaining overlap. Our intervals do not measure
variation between DAS trainings.\looseness=-1

\begin{figure*}[t]
\centering
\includegraphics[width=\textwidth]{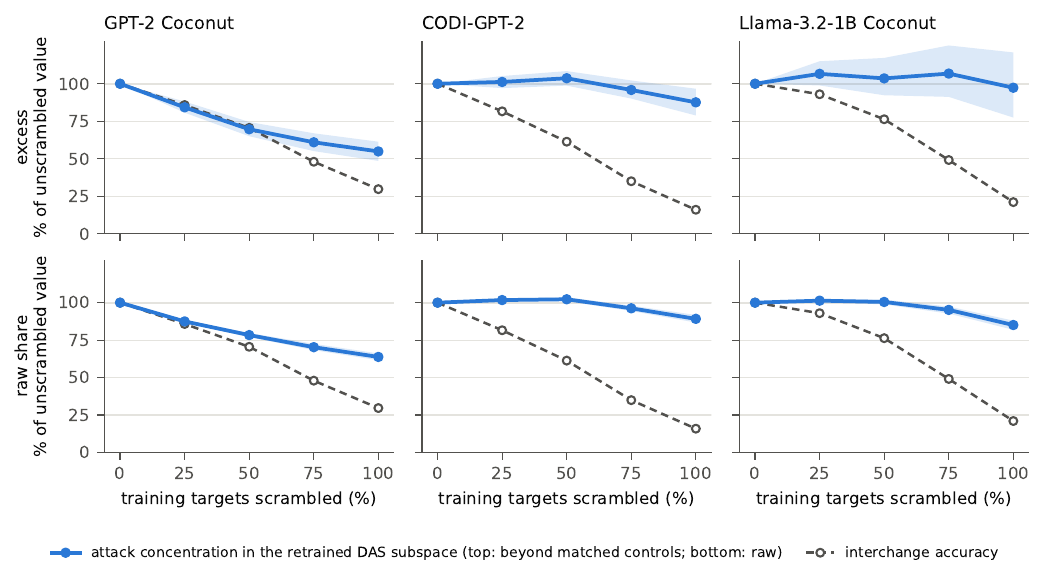}
\caption{\textbf{Scrambling removes most of the interchange accuracy in every model; the excess falls sharply in
GPT-2 Coconut, slightly in CODI-GPT-2 and not detectably in Llama, while the raw share falls in all three.} Each
measure as a percentage of its unscrambled value against the fraction of scrambled training targets (two training
series per level; band: 95\% CI over questions). Top: excess (energy share in the retrained DAS subspace minus that in
its own matched controls); bottom: raw share. Interchange accuracy is normalized to the unscrambled baselines of the
retraining runs (0.82, 0.31 and 0.24). In Llama the share in the matched controls falls together with the
subspace's own share, as its gain spectrum predicts, so the excess stays flat.}
\label{fig:share}
\end{figure*}

Scrambled targets come from a seeded derangement of the training pairs that never assigns a pair its own answer or an
equal one; the scrambled sets are nested within each of the two training series, and every new subspace keeps its last
training epoch, because development IIA on true targets falls by design when targets are scrambled. In absolute terms (mean over the two series), interchange accuracy falls from 0.82 to 0.24 in GPT-2 Coconut (0.18--0.31
across the series), from 0.31 to 0.05 in CODI-GPT-2 and from 0.24 to 0.05 in Llama, and the excess from 0.28 to 0.15,
from 0.14 to 0.12 and from 0.09 to 0.09.
Figure~\ref{fig:share} shows the raw share.

\paragraph{Question sets and baselines.}
In GPT-2 Coconut, the excess in this experiment is measured on the 40 pilot questions (\S\ref{sec:setup}), not on the 67 of the main analysis. In CODI-GPT-2 and Llama, it is measured on the 60 questions of the main analysis; a question enters a slope only if the controls of at least three retrained subspaces pass the matching rules (60 and 48 questions). The unscrambled subspaces of these series are themselves retrained, so their development IIA (0.82, 0.31 and 0.24) differs slightly from that of the primary DAS
subspaces (Table~\ref{tab:models}).

\begin{table*}[!tp]
\centering\small
\setlength{\tabcolsep}{8pt}
\begin{tabular}{@{}lcccc@{}}
\toprule
 & GPT-2 & CODI- & CODI-GPT-2 & Llama-3.2-1B \\
 & Coconut & GPT-2 & + SIM-CoT & Coconut \\
\midrule
Development pairs & 241 & 265 & 258 & 235 \\
DAS subspace & 0.82 & 0.32 & 0.39 & 0.26 \\
From all attacks & 0.69 & 0.09 & 0.24 & 0.02 \\
\quad test-split attacks only & 0.65 & 0.05 & 0.22 & 0.01 \\
\quad validation-split attacks only & 0.51 & 0.04 & 0.10 & 0.00 \\
Value-change axes (top 16) & 0.55 & 0.11 & 0.30 & 0.10 \\
Thought's principal axes (top 16) & 0.37 & 0.08 & 0.16 & 0.10 \\
Random (mean of 5) & 0.00 & 0.00 & 0.00 & 0.00 \\
\midrule
Overlap of attack-derived subspace with DAS & 0.56 & 0.37 & 0.40 & 0.37 \\
\bottomrule
\end{tabular}
\caption{Interchange accuracy through each 16-dimensional subspace on the DAS development pairs. CODI-GPT-2 + SIM-CoT:
trained with SIM-CoT (random mean 0.002). Overlap: mean squared cosine of the principal angles.}
\label{tab:attackiia}
\end{table*}

\subsection{Interchange through a subspace built from the attacks}
\label{app:attackiia}
\textbf{The attacks alone recover an interchange subspace in GPT-2 Coconut, not in CODI-GPT-2 or Llama.} For each model we take all stored unrestricted first-step attacks
on test and validation questions (198, 257 and 192), normalize each to unit norm, and keep the 16-dimensional subspace with the largest mean share of their energy. We measure the interchange accuracy of this subspace, as for DAS (Appendix~\ref{app:setup}), on the DAS
development pairs, which come from GSM8K training questions, so no question is shared with the attacks. DAS used
these pairs for model selection; the attack-derived subspace uses only DAS's position and rank. Baselines on the
same pairs are the DAS subspace, the two principal-axis subspaces of Appendix~\ref{app:matching} and five random 16-dimensional subspaces. We test whether it exceeds the random subspaces and the value-change axes (Appendix~\ref{app:stats}). It exceeds
random in GPT-2 Coconut and CODI-GPT-2 but not significantly in Llama. It exceeds the value-change axes in GPT-2
Coconut, although it is built from 198 attack vectors and the value-change axes from 2178 pairs of a question and its
edited version; it does not exceed them in CODI-GPT-2 and falls below them in Llama (Tables~\ref{tab:attackiia}
and~\ref{tab:cmp_value}). Subspaces built
from the test-split or validation-split attacks alone keep the ordering across models;
in GPT-2 Coconut, the one built from validation-split attacks alone (0.51) falls slightly below the value-change axes
(Table~\ref{tab:attackiia}).\looseness=-1

\textbf{Attacks that do not need a new value find an equally effective subspace.} The attacks' targets are answers of first-step
edits, which require a new first intermediate value. In GPT-2 Coconut we built the subspace in the same way from the 166
stored attacks toward later-step targets, which leave the first intermediate value unchanged, and from an equal number of
first-step attacks. The two support interchange equally often (0.68 and 0.68) and carry the value
across problems about equally often (57\% and 59\% of transplants; Appendix~\ref{app:transplant}); neither difference is
significant. The attacks thus find the region that controls the answer, and in GPT-2 Coconut this region also carries
the value. This does not show that these attacks leave the first value untouched, since a later-step target can also be
reached through a different first intermediate value.

\paragraph{CODI-GPT-2 + SIM-CoT.}
\textbf{This checkpoint falls between the two patterns.} SIM-CoT \citep{wei2025simcot} adds an
auxiliary decoder that decodes each thought of CODI-GPT-2 into one textual reasoning step during training; the
backbone, data and inference are those of CODI-GPT-2, and swapping the thoughts between questions lowers the model's
GSM8K accuracy from 40\% to 4\%. The same code was run on this checkpoint (DAS at thought 1, chosen by the same rule as
in CODI-GPT-2, development IIA 0.39). Its attack-derived subspace produces the edited question's answer on 24\% of development pairs,
more often than CODI-GPT-2's (9\%) but, as in Llama, less often than the value-change axes
(Table~\ref{tab:cmp_value}); built from the test-split or the validation-split attacks alone it reaches 22\% and 10\%,
so the estimate depends on which attacks build it. The two CODI checkpoints were trained separately, so these
differences are consistent with step supervision but do not show that it causes them.\looseness=-1

\subsection{What the attack vectors themselves carry}
\label{app:attackvec}
\textbf{The attacks move the value only part of the way.} The tests of \S\ref{sec:fidelity} probe subspaces with
natural activations; stored attacks show what the attack vectors themselves do (GPT-2 Coconut; medians over the 198 attacks). An attack's component in the DAS subspace points along the natural value change (cosine
0.67) but has about a third of its length (0.30). Alone it reaches the target on 0.5\% of attacks. Attacks toward later-step
targets, which leave the first intermediate value unchanged, put as much energy into the subspace (0.39 against 0.40),
along a direction unrelated to the value change (cosine 0.09). Replacing an attack's DAS component with that of another
value yields that value's answer on 13\% of questions (CODI-GPT-2: 2\%), against 85\% (28\%) for the natural interchange.
The attacks thus move the value only part of the way and complete the change through directions
outside the subspace.

\subsection{Transplanting the value between problems}
\label{app:transplant}
\begin{figure}[!htbp]
\centering
\includegraphics[width=\columnwidth]{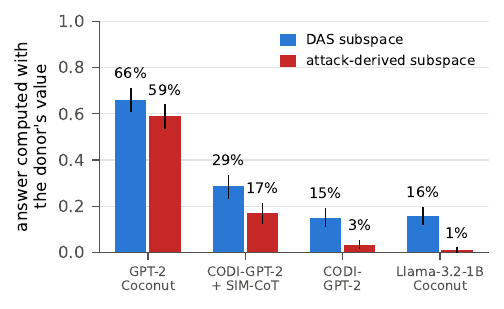}
\caption{\textbf{In GPT-2 Coconut, the receiver often produces the answer implied by the donor's intermediate value;
it rarely copies the donor's final answer.} Share of transplants from a
different problem that yield the receiver's own answer for the donor's intermediate value; each donor's first
intermediate value equals that of the receiver's edited question (mean, 95\% CI over receivers). CODI-GPT-2 + SIM-CoT: at thought 1. Random subspaces: at most 0.3\%; donor's answer: under 1\%.}
\label{fig:transplant}
\end{figure}

\textbf{The transplant separates using the value from copying the donor's answer.} In every interchange above, the donor is the receiving question's own first-step edit, so the target answer is also the donor's
answer, and a swap that carried the donor's answer would succeed as well. For each DAS development pair of each model, we drew four donors from \emph{other} training questions that the
model answers correctly, whose first intermediate value equals that of the receiver's edit and whose answer differs from
both of the receiver's answers. The donor's first-step operands never include the receiver's edited one. Subspaces: DAS, the attack-derived subspace of
Appendix~\ref{app:attackiia} (unchanged) and five random 16-dimensional subspaces; receivers with fewer than four
donors were excluded. In a control with donors that carry the receiver's own value, the answer stays in most cases
(81\%, 69\% and 91\% through DAS).

Through DAS, the receiver computes with the donor's value more often than through random subspaces (which never do) and
far more often than it gives the donor's answer (under 1\% in every model), in all three models; through the
attack-derived subspace it does so above random in GPT-2 Coconut and CODI-GPT-2 but not significantly in Llama
(Table~\ref{tab:cmp_value}; rates in Figure~\ref{fig:transplant}). In CODI-GPT-2 and Llama, transplants through the
attack-derived subspace mostly leave the answer unchanged (80\% and 96\%, against 15\% in GPT-2 Coconut): the directions
the attacks favor rarely change the answer when they carry another problem's natural component. On the GSM8K training
questions about medication doses, the source of Figure~\ref{fig:transplant_example}, the rates are similar.

The transfer holds for every operation the receiving problem applies next. In GPT-2 Coconut, for receivers
whose second step adds, subtracts, multiplies or divides (35, 30, 111 and 38 receivers), 61\% to 74\% of transplants
through DAS and 54\% to 68\% through the attack-derived subspace yield the answer computed with the donor's value.\looseness=-1

\subsection{Prompt-level attacks}
\label{app:gcg}
\textbf{Prompt-level attacks do not single out the DAS subspace.} GCG \citep{zou2023gcg} found 230 short token spans (mostly one or two tokens) that, inserted before the final sentence
of a GPT-2 Coconut question, make the model give the answer of its first-step or later-step edit. The analysis uses the 146 spans that contain no number or quantity word and measures the change they cause in thought 2.
Its share in the DAS subspace exceeds that in the matched controls (25 questions with accepted controls) but not that of
random spans of the same length at the same position ($+0.002$ $[-0.006, 0.010]$, 125 questions,
$p_{\text{Holm}} = 0.78$). GCG and random spans both put about 9\% of the change's energy in the DAS subspace (a random
16-dimensional subspace: 2\%), against 39\% for the state attacks on the same questions.

\end{document}